\ifdefined\pdfoutput
\pdfoutput=1
\fi
\PassOptionsToPackage{hyphens}{url}%
\documentclass[pdflatex,sn-nature]{sn-jnl}

\usepackage{lmodern}
\usepackage[T1]{fontenc}
\usepackage{microtype}
\usepackage{amsmath}

\usepackage{booktabs}
\usepackage{tabularx}
\usepackage{longtable}
\makeatletter
\newcommand{\tablesize}{\tablebodyfont}
\newcommand{\tablesizedense}{\reset@font\fontsize{7bp}{8.5bp}\selectfont}
\def\LT@makecaption#1#2#3{%
  \LT@mcol\LT@cols c{\hbox to\z@{\hss\parbox[t]\LTcapwidth{%
    \tablecaptionfont\raggedright
    #1{#2\hskip2mm}#3\vphantom{y}\par
    \vskip\belowcaptionskip}%
  \hss}}}
\def\ps@headings{%
  \let\@mkboth\markboth
  \def\@oddhead{}\let\@evenhead\@oddhead
  \def\@oddfoot{\hfill\thepage\hfill}\let\@evenfoot\@oddfoot}
\let\ps@plain\ps@headings
\renewcommand\footnoterule{%
  \kern-6.06906\p@
  \ifodd\c@page
     \hrule \@height.2mm \@width\textwidth
  \else
     \hrule \@height.2mm \@width37mm
  \fi
  \kern5.5\p@}
\makeatother

\unnumbered

\newcommand{\breakNature}{\newpage}
\newcommand{\breakPlain}{}
\newcommand{\declaration}[1]{\bmhead*{#1.}}

\newcommand{\papertitle}{Gibberish Detector: High-Accuracy Text Classification Model}
\newcommand{\papertitlenote}{The title is that of the model card's reference entry, under which works already cite the model.}
\newcommand{\paperauthor}{Madhur Jindal}
\providecommand{\orgname}[1]{#1}
\providecommand{\orgaddress}[1]{#1}
\providecommand{\city}[1]{#1}
\providecommand{\state}[1]{#1}
\providecommand{\country}[1]{#1}
\newcommand{\paperaffiliation}{\orgname{Microsoft AI}, \orgaddress{\city{Mountain View}, \state{CA}, \country{USA}}}
\newcommand{\paperemail}{madhurjindal@alumni.iitm.ac.in}
\newcommand{\paperauthornote}{The classifier was built during the author's part-time role as an NLP engineer at Cymorg \newline(\url{https://www.cymorg.com}).}
\newcommand{\paperkeywords}{gibberish detection, text classification, red teaming, machine unlearning, guardrails, fluency, readability, text quality, evaluation metrics}

\makeatletter
\newcommand{\gdifempty}[1]{%
  \if\relax\detokenize\expandafter{#1}\relax
    \expandafter\@firstoftwo\else\expandafter\@secondoftwo\fi}
\makeatother

\providecommand{\tablesize}{\footnotesize}
\providecommand{\tablesizedense}{\tablesize}
\newcommand{\extendeddata}{%
  \setcounter{table}{0}%
  \renewcommand{\tablename}{Extended Data Table}%
  \def\theHtable{ED.\arabic{table}}}

\usepackage{tikz}
\usetikzlibrary{arrows.meta,shapes.geometric}
\usepackage{sansmath}
\definecolor{figink}{HTML}{2B2520}    %
\definecolor{figink2}{HTML}{5C5248}   %
\definecolor{figmuted}{HTML}{8F8579}  %
\definecolor{figfill}{HTML}{F6F1E7}   %
\definecolor{figaccent}{HTML}{5880C2} %
\newcommand{\figfamily}{lmss}
\newcommand{\figfont}{\fontfamily{\figfamily}\fontsize{8}{9.5}\selectfont}
\newcommand{\figfontsmall}{\fontfamily{\figfamily}\fontsize{7}{8.5}\selectfont}
\tikzset{
  nature figure/.style={x=1mm, y=1mm, font=\figfont, text=figink, line width=1pt,
    >={Triangle[length=1.8mm, width=1.5mm]},
    every node/.append style={execute at begin node=\sansmath\strut}},
  fig card/.style={fill=figfill, rounded corners=2mm},
  fig node/.style={draw=figmuted, fill=white, line width=1pt, rounded corners=1.5mm,
    align=center, inner sep=1.2mm, minimum width=34mm, minimum height=9mm},
  fig output/.style={fig node, rounded corners=0.8mm, trapezium, trapezium stretches=true,
    trapezium left angle=72, trapezium right angle=108},
  fig key/.style={fig node, draw=figink, path picture={\fill[figaccent]
    (path picture bounding box.south west) rectangle
    ([xshift=1.4mm]path picture bounding box.north west);}},
  fig chip/.style={draw=figmuted, fill=white, line width=1pt, rounded corners=1mm,
    font=\figfontsmall, inner xsep=1.5mm, inner ysep=0.5mm},
  fig slot/.style={draw=figmuted, fill=white, line width=1pt, dash pattern=on 3pt off 2pt,
    rounded corners=1.5mm, align=center, inner sep=1.2mm, minimum height=10mm},
  fig flow/.style={->, draw=figink2, line width=1pt},
  fig lead/.style={draw=figink2, line width=1pt},
  fig title/.style={font=\figfont\bfseries, anchor=north west, inner sep=0pt},
  fig tag/.style={font=\figfontsmall, text=figink2, anchor=base west, inner xsep=1.4mm,
    inner ysep=0.2mm, rounded corners=1.4mm},
  fig tag new/.style={fig tag, text=figink, fill=figaccent!25},
  fig facts/.style={font=\figfontsmall, anchor=north west, inner sep=0pt},
  fig note/.style={font=\figfontsmall, text=figink2},
}

\makeatletter
\newcommand*{\gd@bibfiles}{}
\newcommand*{\bibfile}[1]{%
  \IfFileExists{#1.bib}%
    {\xdef\gd@bibfiles{\ifx\gd@bibfiles\@empty\else\gd@bibfiles,\fi#1}}%
    {\typeout{shared.tex: #1.bib not found, left out of the bibtex data.}}}
\newcommand*{\printreferences}{%
  \ifx\gd@bibfiles\@empty\expandafter\@firstoftwo\else\expandafter\@secondoftwo\fi
    {\@input@{\jobname.bbl}}%
    {\bibliography{\gd@bibfiles}}}
\makeatother
\bibfile{../refs/usage}
\bibfile{../refs/related}
\bibfile{../refs/attribution}
\bibfile{../refs/extra}

\newcommand{\modelid}{\href{https://huggingface.co/madhurjindal/autonlp-Gibberish-Detector-492513457}{\nolinkurl{madhurjindal/autonlp-Gibberish-Detector-492513457}}}
\newcommand{\modelurl}{\url{https://huggingface.co/madhurjindal/autonlp-Gibberish-Detector-492513457}}

\newcommand{\nWorksConfirmed}{41}
\newcommand{\nWorksViaFrameworkConfirmed}{20}
\newcommand{\nWorksAllConfirmed}{61}
\newcommand{\nWorksAllYearTwentyThreeConfirmed}{1}
\newcommand{\nWorksAllYearTwentyFourConfirmed}{8}
\newcommand{\nWorksAllYearTwentyFiveConfirmed}{11}
\newcommand{\nWorksAllYearTwentySixConfirmed}{41}
\newcommand{\nWorksAllConferenceConfirmed}{30}
\newcommand{\nWorksAllNeurIPSConfirmed}{8}
\newcommand{\nWorksAllICLRConfirmed}{5}
\newcommand{\nWorksAllACLConfirmed}{4}
\newcommand{\nWorksAllEMNLPConfirmed}{3}
\newcommand{\nWorksAllICMLConfirmed}{2}
\newcommand{\nWorksAllOtherVenuesConfirmed}{8}
\newcommand{\nReposConfirmed}{328}
\newcommand{\nReposRunConfirmed}{181}
\newcommand{\nItemsHfDerivedModelConfirmed}{27}
\newcommand{\nItemsDocsTutorialBlogConfirmed}{38}
\newcommand{\nToolsConfirmed}{25}
\newcommand{\nDownloads}{12,066,625}
\newcommand{\downloadsDate}{25 December 2026}
\newcommand{\nBestMonth}{984,742}
\newcommand{\bestMonthDate}{28 May 2023}
\newcommand{\nVerdictDisagreementsRecountWord}{two}
\newcommand{\nWorksJudged}{78}
\newcommand{\nCrtLineLaterConfirmedWord}{five}
\newcommand{\nTraceWorksConfirmed}{61}
\newcommand{\nTraceFamilyUnlearningFluencyConfirmed}{26}
\newcommand{\nTraceFamilyRedteamRewardConfirmed}{7}
\newcommand{\nTraceFamilyRedteamRewardConfirmedWord}{seven}
\newcommand{\nTraceFamilyEvaluationOtherConfirmed}{6}
\newcommand{\nTraceFamilyComparisonConfirmed}{3}
\newcommand{\nTraceFamilyMentionOnlyConfirmed}{3}
\newcommand{\nTraceFamilyMentionOnlyConfirmedWord}{three}
\newcommand{\nPathFilterWorksConfirmed}{16}
\newcommand{\nTraceRouteOpenunlearningReimplementationConfirmedWord}{two}
\newcommand{\nTraceUnlearningNotNamedConfirmed}{14}
\newcommand{\nTraceUnlearningFirstPublicTwentyFourConfirmed}{1}
\newcommand{\nTraceUnlearningFirstPublicTwentyFiveConfirmed}{5}
\newcommand{\nTraceUnlearningFirstPublicTwentySixConfirmed}{20}
\newcommand{\nTraceConventionCleanProbabilityConfirmed}{26}
\newcommand{\nTraceConventionGibberishProbabilityConfirmed}{5}
\newcommand{\nTraceConventionTopLabelConfirmed}{8}
\newcommand{\nTraceConventionLabelRankConfirmed}{3}
\newcommand{\nTraceConventionLlmGuardRuleConfirmed}{7}
\newcommand{\nTraceConventionGuardrailsRuleConfirmed}{1}
\newcommand{\nTraceConventionCoveredConfirmed}{49}
\newcommand{\nTraceConventionNoRuleConfirmedWord}{nine}
\newcommand{\nTraceConventionInferredConfirmedWord}{two}
\newcommand{\nTraceConventionNotCheckedConfirmedWord}{one}
\newcommand{\nScoringConventionsConfirmedWord}{six}
\newcommand{\nTraceCleanProbabilityUnlearningConfirmed}{24}
\newcommand{\nTraceCleanProbabilityNotUnlearningConfirmedWord}{two}
\newcommand{\nTraceUnlearningNotCleanProbabilityConfirmedWord}{two}
\newcommand{\nWorksSteerAndGradeConfirmedWord}{three}
\newcommand{\nWorksSelectionOnlyConfirmedWord}{twelve}
\newcommand{\nRescoreRuns}{90}
\newcommand{\nRescoreMethodsWord}{ten}
\newcommand{\nRescoreModelsWord}{three}
\newcommand{\nRescoreSplitsWord}{three}
\newcommand{\nRescoreSettingsWord}{nine}
\newcommand{\nRescoreAnswers}{19,200}
\newcommand{\nRescoreErrorBound}{0.00001}
\newcommand{\nRescorePairsPerSetting}{45}
\newcommand{\nRescorePairs}{405}
\newcommand{\nRescoreRuleReversed}{34}
\newcommand{\nRescoreCutReversed}{54}
\newcommand{\nRescoreLongLimit}{512}
\newcommand{\nRescoreCutShortensPercent}{51\%}
\newcommand{\nRescoreOverLongLimit}{76}
\newcommand{\nRescoreRuleFirstKeptWord}{six}
\newcommand{\nRescoreRuleFirstTiedWord}{five}
\newcommand{\nRescoreCutFirstKeptWord}{eight}
\newcommand{\nRescoreFirstLostWord}{four}
\newcommand{\nRescoreBarPercent}{95}
\newcommand{\nRescoreRecurLowPercent}{49}
\newcommand{\nRescoreRecurHighPercent}{63}
\newcommand{\nRescoreDraws}{2,000}
\newcommand{\rescorePlanHash}{b0974d435391}
\newcommand{\nParametersMillions}{67}
\newcommand{\nMaxTokens}{512}
\newcommand{\publicDate}{April 2022}
\newcommand{\nCardAccuracy}{97.36\%}
\newcommand{\nCardFOne}{0.9736}
\newcommand{\firstRewardDate}{November 2023}
\newcommand{\firstUnlearningDate}{September 2024}
\newcommand{\redrftCodeDate}{May 2025}
\newcommand{\guardrailToolsDate}{February 2024}
\newcommand{\openUnlearningDate}{May 2025}
\newcommand{\nLLMGuardPromptThreshold}{0.97}
\newcommand{\nLLMGuardFirstThreshold}{0.7}
\newcommand{\llmGuardPromptThresholdDate}{May 2024}
\newcommand{\nLLMGuardOutputThreshold}{0.7}
\newcommand{\nLLMGuardInputLimit}{512}
\newcommand{\nGuardrailsThreshold}{0.5}
\newcommand{\nExampleCleanProbability}{0.4}
\newcommand{\nExampleLLMGuardScore}{0.6}
\newcommand{\nDataFilterLimit}{0.1}
\newcommand{\nOpenUnlearningTofuLimit}{32}
\newcommand{\nOpenUnlearningMuseLimit}{512}
\newcommand{\nAltPOInputLimit}{256}
\newcommand{\nToolRulesOutsideTableConfirmedWord}{three}
\newcommand{\searchEndDate}{27 December 2026}
\newcommand{\nScholarCitationsWord}{four}
\newcommand{\scholarListShortDate}{December 2026}
\newcommand{\nSearchAgentsSharingReviewerModelWord}{one}
\newcommand{\nDownloadApiReadingsWord}{one}
\newcommand{\nDownloadWindowDays}{30}
\newcommand{\trackerFirstDate}{July 2024}
\newcommand{\nRescoreSeed}{0}
\newcommand{\nRescoreRuleFirstLostWord}{three}
\newcommand{\nRescoreCutFirstLostWord}{one}
\newcommand{\nReviewersConfirmedWorks}{60}
\newcommand{\nReviewersOtherWorks}{18}
\newcommand{\nDocsLanguagesWord}{five}
\newcommand{\nDownloadsMillionsFloor}{12}
\newcommand{\nReposOfWorksConfirmed}{24}
\newcommand{\evidenceurl}{\url{https://github.com/Madhur-1/gibberish-detector-evidence}}

\definecolor{gdlink}{HTML}{1F4E9E}
\hypersetup{pdftitle={\papertitle},pdfauthor={\paperauthor},citecolor=gdlink,linkcolor=gdlink,urlcolor=gdlink}

\makeatletter
\g@addto@macro\bibfont{\@rightskip\@flushglue \rightskip\@rightskip}
\makeatother

\newcommand{\gdtitlemark}{\textasteriskcentered}
\newcommand{\gdauthormark}{\textdagger}
\makeatletter
\newcommand{\gdfrontnote}[2]{%
  \gdifempty{#2}{}{%
    \begingroup
    \renewcommand{\thefootnote}{#1}%
    \let\gd@linkurl\hyper@linkurl
    \NoHyper\footnotetext{\let\hyper@linkurl\gd@linkurl #2}\endNoHyper%
    \endgroup}}
\makeatother
\newcommand{\printfrontnotes}{\gdfrontnote{\gdtitlemark}{\papertitlenote}\gdfrontnote{\gdauthormark}{\paperauthornote}}
\makeatletter
\newcommand{\gdemailline}{%
  \gdifempty{\paperemail}{}{\g@addto@macro\auaddress{{\href{mailto:\paperemail}{\nolinkurl{\paperemail}}\par}}}}
\makeatother

\begin{document}

\title[\papertitle]{\papertitle\gdifempty{\papertitlenote}{}{\rlap{\textsuperscript{\normalfont\gdtitlemark}}}}
\author{\paperauthor\gdifempty{\paperauthornote}{}{\textsuperscript{\normalfont\gdauthormark}}}
\gdifempty{\paperaffiliation}{}{\affil{\paperaffiliation}}
\gdemailline
\abstract{Before the generative AI era, Gibberish Detector was built to keep gibberish out of conversational chatbots.
Its use has since grown far beyond anything it was built for.
Meant to check what people type, this small classifier has over \nDownloadsMillionsFloor{}~million downloads and today judges what language models write.
In red teaming, it steers attacking models towards readable prompts; in machine unlearning, it measures fluency after models are made to forget, often without being named.
Neither role was expected.
It has also become a standard: the default model of LLM Guard's Gibberish scanner~\cite{protectai2023llmguard}, the only model of Guardrails AI's gibberish validator~\cite{guardrailsai2024gibberish} and the classifier behind OpenUnlearning's optional fluency metric~\cite{dorna2025openunlearning}.
Yet conflicting rules can turn identical predictions into different scores or guardrail decisions.
Re-scoring \nRescoreRuns{} public unlearning runs shows that how fluency is scored can change which of two methods scores higher.
Naming the classifier is not enough.
This paper traces it through \nWorksAllConfirmed{} scholarly works and \nToolsConfirmed{} tools and packages, proposes one reporting rule to make results comparable, and suggests seven uses, each with the test it needs.
}
\maketitle
\vspace{-6pt}
\printfrontnotes

\breakNature
Every word in `Madhur study in a teacher' makes sense.
The sentence does not.
The example sits in the description of my text classifier, public since at least \publicDate{}.
The classifier originated in conversational chatbots designed to train a company's workforce.
Before the generative AI era, these chatbots used text embeddings to map each typed reply onto one of a fixed set of options.
Because every reply had to resolve to some option, even gibberish could find a match, and the chatbot could be gamed.
The classifier was built to close that loophole.

Built to check what people type, it now also judges what language models write.
In red teaming, its score rewards an attacking model for prompts that stay readable; in machine unlearning, it measures the fluency of a model made to forget.
I anticipated neither role: until this study, every purpose its description named was for incoming text, such as user input or datasets, and none for text that a model writes.
Meanwhile it has become a standard, written into two guardrail tools and an unlearning benchmark.
This paper traces it through \nWorksAllConfirmed{} confirmed scholarly works and \nToolsConfirmed{} tools and packages.
It shows that its users do not agree on how to turn its output into a score, tests whether that choice matters, and proposes one rule for reporting it.

\breakPlain
Gibberish Detector (\modelid) is a small model that asks one thing of a text: how much of its meaning is lost.
It is a DistilBERT base (uncased) model~\cite{sanh2019distilbert} with \nParametersMillions{}~million parameters, fine-tuned to classify English text as clean, mild gibberish, word salad or noise (Table~\ref{tab:labels}).
In word salad the words mean something but the phrase does not; in noise not even the words do.
A softmax turns the model's four outputs into probabilities that sum to one.
Its model card reports a validation accuracy of \nCardAccuracy{}.

\begin{table}[tp]
\centering
\caption{\textbf{The four levels of Gibberish Detector.} Descriptions are shortened from the model card; the examples are the card's own. The model's configuration numbers the labels from zero as clean, mild gibberish, noise, word salad, which is not the order of severity shown here.}
\label{tab:labels}
\tablesize
\begin{tabularx}{\linewidth}{@{}l >{\raggedright\arraybackslash}X l@{}}
\toprule
\textbf{Label} & \textbf{Description} & \textbf{Example} \\
\midrule
\texttt{clean} &
  A complete and meaningful sentence &
  \texttt{I love this website} \\
\addlinespace
\texttt{mild gibberish} &
  A sentence made incoherent by errors of grammar, word sense or syntax in one part &
  \texttt{Madhur study in a teacher} \\
\addlinespace
\texttt{word salad} &
  Words that make sense on their own but not together as a phrase &
  \texttt{22 madhur old punjab pickle chennai} \\
\addlinespace
\texttt{noise} &
  Words with no meaning even on their own &
  \texttt{dfdfer fgerfow2e0d qsqskdsd djksdnfkff swq.} \\
\bottomrule
\end{tabularx}
\end{table}

The job it was built for is filtering: a text is read, then kept, flagged or dropped.
That job continues: \nPathFilterWorksConfirmed{} confirmed works screen text with the classifier, in datasets, in studies of attacks or in guardrails, which check text entering or leaving a language model.
One study removed gibberish survey responses with it, and by hand~\cite{maes2026their}; another drops the junk pages that OCR leaves in training data~\cite{logani2025aipowered}.
In both examples, the classifier screens existing text rather than steering a model that writes it.

The first unexpected role came in 2023, in red teaming, the search for inputs that make a model fail.
In automated red teaming by reinforcement learning, one language model is rewarded for writing prompts that make another misbehave~\cite{perez2022red}.
A prompt need not make sense to work: unconstrained attacks typically produce gibberish strings~\cite{jain2023baseline}.
Such prompts are a poor test of the failures that users meet~\cite{perez2022red}, and unnatural, high-perplexity prompts are easy to defend against with filters~\cite{lee2024diverse}.
One remedy is a term in the attacking model's reward that favours readable prompts.

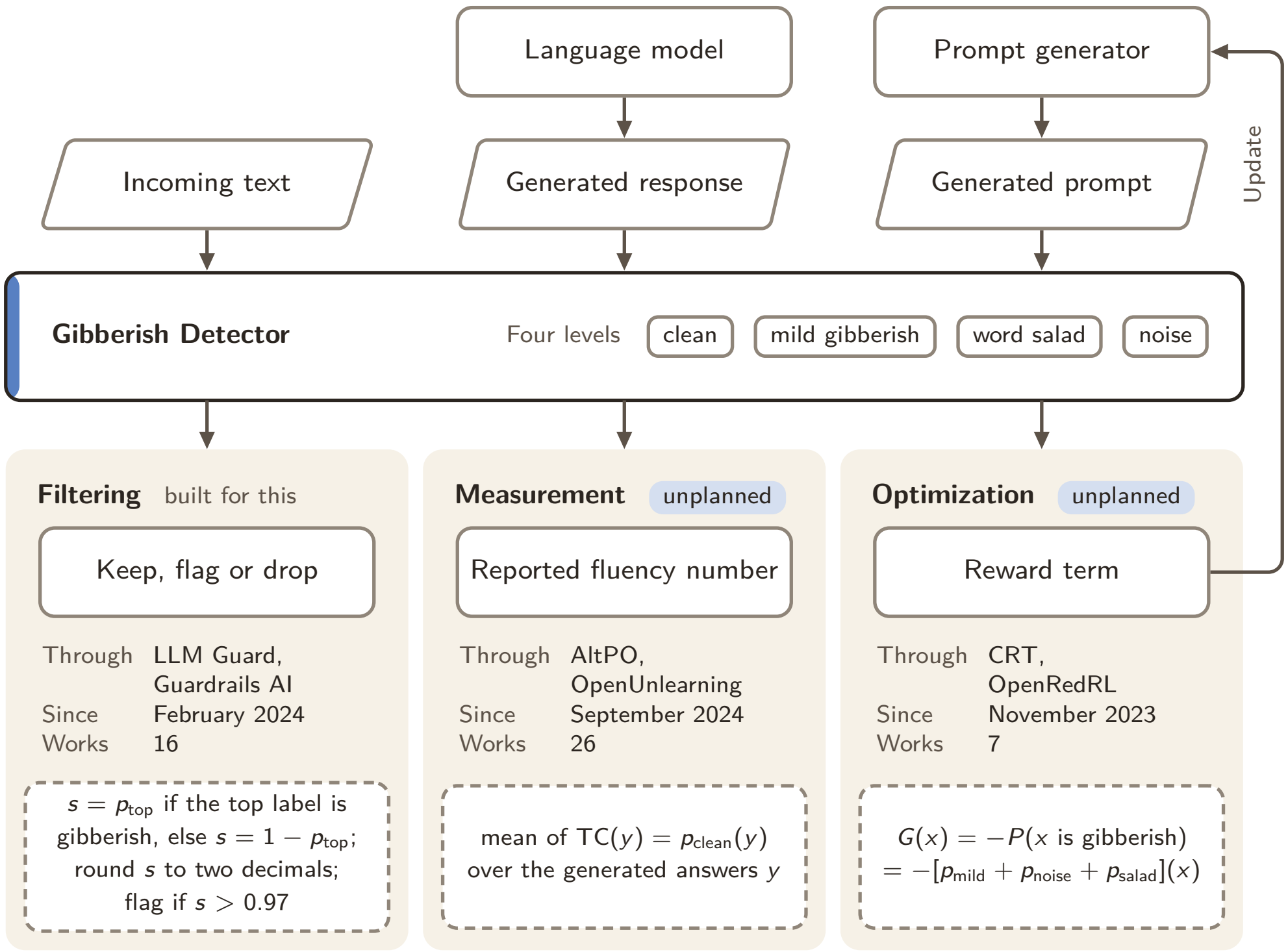
\begin{figure}[t]
\centering
\newcommand{\rolesFilterToolA}{LLM Guard,}
\newcommand{\rolesFilterToolB}{Guardrails AI}
\newcommand{\rolesFilterSince}{\guardrailToolsDate}
\newcommand{\rolesFilterWorks}{\nPathFilterWorksConfirmed}
\newcommand{\rolesFilterFormula}{\figfontsmall $s=p_{\mathrm{top}}$ if the top label is\\ \figfontsmall gibberish, else $s=1-p_{\mathrm{top}}$;\\ \figfontsmall round $s$ to two decimals;\\ \figfontsmall flag if $s>\nLLMGuardPromptThreshold$}
\newcommand{\rolesMeasureToolA}{AltPO,}
\newcommand{\rolesMeasureToolB}{OpenUnlearning}
\newcommand{\rolesMeasureSince}{\firstUnlearningDate}
\newcommand{\rolesMeasureWorks}{\nTraceFamilyUnlearningFluencyConfirmed}
\newcommand{\rolesMeasureFormula}{\figfontsmall mean of $\mathrm{TC}(y)=p_{\mathrm{clean}}(y)$\\ \figfontsmall over the generated answers $y$}
\newcommand{\rolesOptimizeToolA}{CRT,}
\newcommand{\rolesOptimizeToolB}{OpenRedRL}
\newcommand{\rolesOptimizeSince}{\firstRewardDate}
\newcommand{\rolesOptimizeWorks}{\nTraceFamilyRedteamRewardConfirmed}
\newcommand{\rolesOptimizeFormula}{\figfontsmall $G(x)=-P(x\ \mathrm{is\ gibberish})$\\ \figfontsmall $=-[p_{\mathrm{mild}}+p_{\mathrm{noise}}+p_{\mathrm{salad}}](x)$}
\newcommand{\rolesfacts}[4]{\begin{tabular}{@{}>{\color{figink2}}l@{\hspace{2mm}}l@{}}
  Through & #1\\ & #2\\ Since & #3\\ Works & #4\end{tabular}}
\begin{tikzpicture}[nature figure, fig slot/.append style={minimum width=37mm, minimum height=14.5mm}]
  \node[fig output] (fText)      at ( 20.5, -18.0) {Incoming text};
  \node[fig node]   (mModel)     at ( 63.0,  -4.5) {Language model};
  \node[fig output] (mResponse)  at ( 63.0, -18.0) {Generated response};
  \node[fig node]   (oGenerator) at (105.5,  -4.5) {Prompt generator};
  \node[fig output] (oPrompt)    at (105.5, -18.0) {Generated prompt};
  \draw[fig flow] (mModel) -- (mResponse);
  \draw[fig flow] (oGenerator) -- (oPrompt);

  \node[fig key, minimum width=126mm, minimum height=13mm] (detector) at (63, -33.5) {};
  \node[font=\figfont\bfseries, anchor=west, inner sep=0pt] at (4.5, -33.5) {Gibberish Detector};
  \node[fig chip, anchor=east] (lNoise) at (122.5, -33.5) {noise};
  \node[fig chip, anchor=east] (lSalad) at ([xshift=-2mm]lNoise.west) {word salad};
  \node[fig chip, anchor=east] (lMild)  at ([xshift=-2mm]lSalad.west) {mild gibberish};
  \node[fig chip, anchor=east] (lClean) at ([xshift=-2mm]lMild.west) {clean};
  \node[fig note, anchor=east, inner sep=0pt] at ([xshift=-2.5mm]lClean.west) {Four levels};
  \draw[fig flow] (fText)     -- (fText |- detector.north);
  \draw[fig flow] (mResponse) -- (mResponse |- detector.north);
  \draw[fig flow] (oPrompt)   -- (oPrompt |- detector.north);

  \path[fig card] (0, -45) rectangle (41, -96);
  \draw[fig flow] (20.5, -40) -- (20.5, -45);
  \node[fig title] (fName) at (3, -48) {Filtering};
  \node[fig tag] at ([xshift=0.6mm]fName.base east) {built for this};
  \node[fig node]  (fOut) at (20.5, -57.5) {Keep, flag or drop};
  \node[fig facts] at (3.5, -64.5) {\rolesfacts{\rolesFilterToolA}{\rolesFilterToolB}{\rolesFilterSince}{\rolesFilterWorks}};
  \node[fig slot] at (20.5, -86.5) {\rolesFilterFormula};

  \path[fig card] (42.5, -45) rectangle (83.5, -96);
  \draw[fig flow] (63, -40) -- (63, -45);
  \node[fig title] (mName) at (45.5, -48) {Measurement};
  \node[fig tag new] at ([xshift=2mm]mName.base east) {unplanned};
  \node[fig node]  (mOut) at (63, -57.5) {Reported fluency number};
  \node[fig facts] at (46, -64.5) {\rolesfacts{\rolesMeasureToolA}{\rolesMeasureToolB}{\rolesMeasureSince}{\rolesMeasureWorks}};
  \node[fig slot] at (63, -86.5) {\rolesMeasureFormula};

  \path[fig card] (85, -45) rectangle (126, -96);
  \draw[fig flow] (105.5, -40) -- (105.5, -45);
  \node[fig title] (oName) at (88, -48) {Optimization};
  \node[fig tag new] at ([xshift=2mm]oName.base east) {unplanned};
  \node[fig node]  (oOut) at (105.5, -57.5) {Reward term};
  \node[fig facts] at (88.5, -64.5) {\rolesfacts{\rolesOptimizeToolA}{\rolesOptimizeToolB}{\rolesOptimizeSince}{\rolesOptimizeWorks}};
  \node[fig slot] at (105.5, -86.5) {\rolesOptimizeFormula};
  \draw[fig flow, rounded corners=1.4mm] (oOut.east) -- (130, -57.5) -- (130, -4.5) -- (oGenerator.east);
  \node[fig note, rotate=90] at (127.2, -16) {Update};
\end{tikzpicture}
\caption{\textbf{One classifier, three roles.} A softmax turns the classifier's four outputs for a text into a probability for each label. Filtering is the job it was built for. In the measurement example, AltPO reports the mean probability of clean as text cleanness~\cite{mekala2025alternate}. OpenUnlearning uses it as the fluency part of its utility score~\cite{dorna2025openunlearning}. Neither puts it in the training loss. In the optimization example, the text is a prompt from a generator in training: Curiosity-driven Red-teaming (CRT) adds the negated probability of gibberish to its reward~\cite{hong2024curiositydriven}, so the score helps shape later prompts (arrow). The penalty runs from zero, for a prompt the classifier is sure is clean, to minus one. The filtering formula is the default rule of LLM Guard for prompts~\cite{protectai2023llmguard}. Each formula is that of one published use, not of every work on the path. Each path names two examples; `Since' gives the earlier date: for a tool the date it took up the model, for a work its earliest dated version. Works: confirmed works that the usage study assigns to the path. Filtering: works that screen text with the classifier in guardrails, in datasets and in studies of attacks. Measurement: works on unlearning that score a model's output; their earliest dated versions are from 2024 (\nTraceUnlearningFirstPublicTwentyFourConfirmed{}), 2025 (\nTraceUnlearningFirstPublicTwentyFiveConfirmed{}) and 2026 (\nTraceUnlearningFirstPublicTwentySixConfirmed{}). Optimization: works that attack models or guardrails and use the score as a reward, a cost or a search signal.}
\label{fig:roles}
\end{figure}

Curiosity-driven Red-teaming (CRT) is the earliest paper in the study to build that term from the classifier: a review copy dated \firstRewardDate{}, published at ICLR in 2024~\cite{hong2024curiositydriven}.
CRT penalizes each instruction that the attacking model writes by the classifier's probability that it is gibberish, so that instructions `appear natural and human-like'.
A policy update then favours, other terms being equal, instructions to which the classifier gives a higher probability of clean.
The study confirmed \nCrtLineLaterConfirmedWord{} later works that cite CRT and use the classifier's score as a reward or a cost, among them DiveR-CT~\cite{zhao2025diverct} and the benchmark OpenRedRL~\cite{zheng2027openredrl}.
With CRT and one search for prompts that bypass a guardrail~\cite{hackett2026branch}, \nTraceFamilyRedteamRewardConfirmedWord{} works steer attack prompts with the score (Fig.~\ref{fig:roles}).

The second unexpected role came in 2024, in machine unlearning, where the aim is for a model to forget an answer without forgetting how to answer.
Suppose a model must forget that Paris is the capital of France.
Asked for the capital, it can now answer `I don't know' or `xqz rtp'.
Neither answer contains the word Paris, and only one is language.
A test that asks only whether Paris came back passes both answers, so unlearning needs a second measure: whether the model still writes intelligible text.
The creators of TOFU, an unlearning benchmark of questions about fictitious authors, report that models produce gibberish early in unlearning yet can still score well on forgetting~\cite{maini2024tofu}.
They therefore pair that score with model utility, a score for the knowledge a model should keep.

The classifier became that measure in two steps: one paper, then one benchmark.
The earliest use the study found is AltPO, a preprint of \firstUnlearningDate{} published at COLING in 2025~\cite{mekala2025alternate}.
AltPO scores each answer to a question the model should have forgotten by the classifier's probability of the label clean, and reports the mean as an alternative to judging answers with a language model.
In \openUnlearningDate{} the first two authors of AltPO added that mean to OpenUnlearning, the unlearning benchmark they develop, as an optional metric~\cite{dorna2025openunlearning}.
The benchmark's paper, published at NeurIPS in 2025, renamed the number fluency, credits AltPO for it and makes it one of two parts of the utility score by which it compares unlearning methods.
The study confirmed \nTraceFamilyUnlearningFluencyConfirmed{} works that measure the output of an unlearned model with the classifier, most of them from 2026.
Of the \nTraceFamilyUnlearningFluencyConfirmed{}, \nTraceUnlearningNotNamedConfirmed{} use the benchmark's metric and name the benchmark, never the classifier, in their text: one writes of `OpenUnlearning's pretrained gibberish classifier'~\cite{turani2026inferencetime}.

Set side by side, the two roles use one number in two ways (Fig.~\ref{fig:roles}).
The reward penalty subtracts the sum of the three gibberish probabilities; the fluency metric keeps the fourth, the probability of clean.
The four sum to one, so the penalty is the clean probability minus one: given the same probabilities, the two scores rank any pair of texts identically, up to rounding.
What differs is where the number goes.
In unlearning a score built on the classifier goes into a reported result, in all but one of the \nTraceFamilyUnlearningFluencyConfirmed{} works.
In \nWorksSelectionOnlyConfirmedWord{} of these it also helps to choose which model is reported, and the study found no use of the score in a training loss.
In CRT the score goes into the reward and helps shape later prompts.
In both applications, the text determines the score.
In red teaming, the score also helps determine the text.

Along the way the classifier became a standard part of other people's tools.
In \guardrailToolsDate{} two guardrail tools wrote the classifier into their code: Guardrails AI as the only model of its gibberish validator~\cite{guardrailsai2024gibberish}, LLM Guard as the default model of its Gibberish scanner~\cite{protectai2023llmguard}.
Both still name it in their code, and OpenUnlearning's configuration of its fluency metric names this classifier and no other.
The Hugging Face Hub has counted more than \nDownloadsMillionsFloor{}~million downloads of the model.
In all, the code trace covers \nToolsConfirmed{} tools and packages that turn this checkpoint, or a copy of it, into a score or a decision.
Tools from Infosys~\cite{infosys2025toolkit} and Michelin~\cite{michelin2024llminspector} are among them.
Hundreds of code repositories name the model, a copy of it or a tool feature that runs it.
The study further confirmed \nItemsDocsTutorialBlogConfirmed{} tutorials, documentation pages and blog posts in \nDocsLanguagesWord{} languages, including guides from Alibaba Cloud~\cite{alibabacloud2024garbled} and Red Hat~\cite{redhat2025guardrailslab}.

The number of confirmed works has grown every year since 2023, and most of them do not show in the model's citation count on Google Scholar.
Two thirds of the \nWorksAllConfirmed{} confirmed works carry the year 2026, and about half are conference papers, published or accepted at NeurIPS, ICLR, ACL, EMNLP, ICML and other venues.
Of the \nWorksAllConfirmed{}, \nWorksConfirmed{} name the model in their text; the other \nWorksViaFrameworkConfirmed{} use it through a tool's feature, or their own copy of that feature.
In \scholarListShortDate{} Google Scholar listed \nScholarCitationsWord{} of the \nWorksAllConfirmed{} as citing the model.
Using a model without naming it has a precedent: an audit of language-model training pipelines found one that a tool runs by default and the downstream model's paper does not name~\cite{adhikesaven2026which}.

\begingroup
\setlength{\topsep}{0pt}
\begin{table}[tp]
\centering
\caption{\textbf{One classifier, \nScoringConventionsConfirmedWord{} scoring conventions.} Each row is one way in which works and tools turn the classifier's four probabilities into a result. A convention is a formula and a path of Fig.~\ref{fig:roles} is a role, so one convention can serve more than one role. $p_{\mathrm{clean}}$, $p_{\mathrm{mild}}$, $p_{\mathrm{noise}}$ and $p_{\mathrm{salad}}$ are the probabilities of the four labels and sum to one; $p_{\mathrm{top}}$ is the largest of them, and $t$ is a threshold. Works: confirmed works that the usage study puts under the convention, from their own text or code or from the tool or metric they use. The study's trace of each work marks \nTraceConventionInferredConfirmedWord{} assignments as inferred, and \nTraceConventionNotCheckedConfirmedWord{} as resting on a passage that I verified and the study's AI reviewers (Methods) could not check. A work with two conventions is counted in both rows. The first row's \nTraceConventionCleanProbabilityConfirmed{} works and the \nTraceFamilyUnlearningFluencyConfirmed{} of the measurement path of Fig.~\ref{fig:roles} are overlapping sets, not the same set: \nTraceCleanProbabilityUnlearningConfirmed{} works are in both. The path's other \nTraceUnlearningNotCleanProbabilityConfirmedWord{} follow another rule or state none, and the row's other \nTraceCleanProbabilityNotUnlearningConfirmedWord{} belong to other paths. The \nScoringConventionsConfirmedWord{} cover \nTraceConventionCoveredConfirmed{} of the \nTraceWorksConfirmed{} works traced; for \nTraceConventionNoRuleConfirmedWord{} more, the study could not determine how the four probabilities became a score or a decision, and \nTraceFamilyMentionOnlyConfirmedWord{} only mention the model. Outside these \nScoringConventionsConfirmedWord{}, \nToolRulesOutsideTableConfirmedWord{} tools have rules of their own; the study found no use of those rules in the works it traced. The order of the rows carries no ranking.}
\label{tab:use}
\tablesizedense
\setlength{\tabcolsep}{4pt}
\setlength{\defaultaddspace}{0.35em}
\begin{tabularx}{\linewidth}{@{}>{\raggedright\arraybackslash}p{0.12\linewidth}
    >{\raggedright\arraybackslash}X
    >{\raggedright\arraybackslash}p{0.29\linewidth}
    >{\raggedright\arraybackslash}p{0.20\linewidth} r@{}}
\toprule
\textbf{Convention} & \textbf{What is scored, and the rule} & \textbf{Unit; threshold, cut-off or cap} & \textbf{Who computes it; published example} & \textbf{Works} \\
\midrule
Clean probability
  & $p_{\mathrm{clean}}$ of a generated text, higher is better; averaged over a set of texts, compared between two models, or used in a reward
  & For fluency: the mean over answers or continuations. Classifier input limits, special tokens included: \nOpenUnlearningTofuLimit{} tokens on TOFU and \nOpenUnlearningMuseLimit{} on MUSE~\cite{shi2024muse} in OpenUnlearning; \nAltPOInputLimit{} in the code of AltPO. Waizman and colleagues divide the mean by the value before unlearning and cap the ratio at one~\cite{waizman2026erase}
  & OpenUnlearning (named gibberish in its code, fluency in its paper); AltPO, in its paper and its code. Text cleanness~\cite{mekala2025alternate}; fluency~\cite{dorna2025openunlearning}
  & \nTraceConventionCleanProbabilityConfirmed{} \\
\addlinespace
Gibberish probability
  & $p_{\mathrm{mild}}+p_{\mathrm{noise}}+p_{\mathrm{salad}}$, the probability that remains beside $p_{\mathrm{clean}}$; negated as a reward penalty, or constrained as a cost
  & One generated prompt, or one row of data. DiveR-CT constrains the mean gibberish cost over generated prompts~\cite{zhao2025diverct}. In the pipeline's example settings, a row is kept only if its gibberish probability is below \nDataFilterLimit{}
  & The code of CRT; the example settings of a data-quality pipeline~\cite{laion2023riverbed}. Gibberish penalty~\cite{hong2024curiositydriven,wang2026genbreak}
  & \nTraceConventionGibberishProbabilityConfirmed{} \\
\addlinespace
Top label
  & The most likely of the four labels. Studies count texts per label or flag selected labels, sometimes with a confidence threshold
  & One text, or one sentence: one thesis flags a code comment when any of its sentences is classified as gibberish~\cite{trotta2024finegrained}
  & Each study, by its own rule on the label; tools that return the top label. Response filter~\cite{zade2026inferencetime}; dataset check~\cite{calamai2025benchmarking}
  & \nTraceConventionTopLabelConfirmed{} \\
\addlinespace
Label rank
  & The rank of the most likely label, from zero for noise to three for clean; averaged over sentences or texts, or scaled into another score
  & One sentence, in one paper's definition~\cite{wang2025bias}, or one generated text~\cite{wang2026observations}; then the mean over the set
  & Each study, by its own definition. Generation quality~\cite{wang2026observations}
  & \nTraceConventionLabelRankConfirmed{} \\
\addlinespace
LLM Guard score
  & $s=p_{\mathrm{top}}$ if the most likely label is a gibberish label, else $s=1-p_{\mathrm{top}}$; $s$ is rounded to two decimals, and the text is flagged if $s>t$
  & By default one whole text, a prompt or a model output; up to \nLLMGuardInputLimit{} tokens are read. Default $t$: \nLLMGuardPromptThreshold{} for prompts (\nLLMGuardFirstThreshold{} until \llmGuardPromptThresholdDate{}), \nLLMGuardOutputThreshold{} for model outputs. A higher $t$ is more lenient: a text must score higher to be flagged
  & LLM Guard's Gibberish scanner and the tools built on it. Scanner at the library's default threshold for prompts~\cite{abasikelesturgut2026deletion}
  & \nTraceConventionLlmGuardRuleConfirmed{} \\
\addlinespace
Guardrails AI rule
  & A sentence passes if its most likely label is clean and $p_{\mathrm{clean}}>t$; one failed sentence fails the text
  & By default each sentence is checked on its own. Default $t$: \nGuardrailsThreshold{}. A higher $t$ is stricter: a sentence needs a higher clean probability to pass
  & Guardrails AI's gibberish validator; MLflow's scorer. Validator as the obstacle to an attack~\cite{mamun2024covertex}
  & \nTraceConventionGuardrailsRuleConfirmed{} \\
\bottomrule
\end{tabularx}
\end{table}
\endgroup

Its users do not agree on how to turn four probabilities into one score.
Table~\ref{tab:use} groups what the works and tools compute into \nScoringConventionsConfirmedWord{} scoring conventions.
They reach beyond the two unexpected roles: a study of bias amplification defines a text quality index as the mean rank of a sentence's label~\cite{wang2025bias}.
Because they differ, identical predictions can give different results.
Take a one-sentence text whose most likely label is clean, with a probability of \nExampleCleanProbability{}.
LLM Guard scores it one minus that probability, \nExampleLLMGuardScore{}, below its default thresholds, and passes it; Guardrails AI by default requires a clean probability above \nGuardrailsThreshold{} and fails it.
Even works that share OpenUnlearning's fluency metric differ.
One reports the mean clean probability~\cite{turani2026inferencetime}; another divides it by its value before unlearning, caps the ratio at one and uses it in a composite utility score~\cite{waizman2026erase}.

The choice matters: it can decide which of two methods scores higher.
To test this, the study re-scored \nRescoreRuns{} public unlearning runs on TOFU~\cite{joaoboer2026tofuruns}, making two changes one at a time.
The first is how much of each answer is read: on TOFU, OpenUnlearning passes at most \nOpenUnlearningTofuLimit{} tokens to the classifier, which itself accepts \nMaxTokens{}, and the study raised that limit to \nRescoreLongLimit{}.
The cut at \nOpenUnlearningTofuLimit{} tokens shortens about half of the answers.
The second is a counting rule, which scores each method by the share of its answers whose most likely label is clean, rather than by their mean clean probability.
Reading up to \nRescoreLongLimit{} tokens reversed which of two methods scored higher on fluency in \nRescoreCutReversed{} of \nRescorePairs{} pairwise comparisons; the counting rule did so in \nRescoreRuleReversed{}.
Even so, the method that scores best on the benchmark's fluency metric kept first place, alone or tied, in most of the \nRescoreSettingsWord{} combinations of model and forget set under either change.
Where it lost first place, the leaders varied with the questions drawn (Methods), so the study names no new winner.

\breakNature
\breakPlain
To make results comparable, I propose one reporting rule.
A study that uses the classifier states the checkpoint and its revision, how much of each text the classifier reads, how the four probabilities become one number, any threshold, and the unit and aggregation.
It also states whether the same score was optimized, in training or in model selection.
The last clause has a reason.
In \nWorksSteerAndGradeConfirmedWord{} works of the study, not all of them in red teaming, scores from the same classifier guided training, or the choice of training data, and also entered the reported results~\cite{zheng2027openredrl,ding2025redtopic,wang2026observations}.
Such a score is not independent evidence of what the training achieved.
The four labels belong to the model.
The decision belongs to the study.

\begin{table}[tbp]
\centering
\caption{\textbf{Seven suggested uses, each with the test it needs.} These are suggestions. None is tested in this paper.}
\label{tab:suggestions}
\tablesize
\begin{tabularx}{\linewidth}{@{}>{\raggedright\arraybackslash}p{0.19\linewidth}
    >{\raggedright\arraybackslash}X
    >{\raggedright\arraybackslash}X@{}}
\toprule
\textbf{Where} & \textbf{Suggested use} & \textbf{Test} \\
\midrule
After a model is changed &
  Score the fluency of a model's answers after it is edited, compressed, fine-tuned or steered. &
  Compare the score with readers' ratings of the same answers. \\
\addlinespace
Text on its way into a model or agent &
  Drop gibberish prose from scraped data, retrieved passages and transcripts before a model or agent reads it. &
  Measure task performance with the filter and without it. \\
\addlinespace
Training against the score &
  Require the score to stay above a minimum; do not maximize it. &
  Train with a minimum, with maximization and with neither, and let readers judge the text. \\
\addlinespace
A system in use &
  Track the share of text labelled gibberish in a live system's inputs or outputs, and raise an alarm when it jumps. &
  Check whether such jumps coincide with known faults, such as a broken model update or a failed data feed. \\
\addlinespace
Surveys &
  Before flagged survey responses are dropped, look at who wrote them. &
  Check whether the writers who are dropped differ from those who are kept. \\
\addlinespace
Other languages &
  Keep the four levels when a classifier is built for another language. &
  Check that annotators agree on the four levels before a classifier is trained. \\
\addlinespace
The levels themselves &
  Study the four levels as a scale of how much meaning is lost. &
  Check whether the level of a text predicts how often readers recover its meaning. \\
\bottomrule
\end{tabularx}
\end{table}

The classifier's answer is narrow, and so is what a score built on it can show.
The four levels describe intelligibility and are not defined for code or tables.
They say nothing about who wrote a text, whether a readable prompt is an attack, or whether a text is true: `Lyon is the capital of France' is perfectly good English.
A high fluency score does not show that the model forgot the answer.
Neither the model card nor this paper measures how well a score built from the four labels tracks readers' judgements of fluency in generated text.
The classifier was built for English, and at most \nMaxTokens{} tokens reach it at a time.
Two models whose TOFU answers agree up to the \nOpenUnlearningTofuLimit{}-token cut get the same fluency score, even if one turns to gibberish right after it.
A generator trained on the score is rewarded for whatever the classifier prefers, whether or not a reader agrees.

I suggest seven uses, each with the test it needs (Table~\ref{tab:suggestions}).
Four concern models and systems: scoring fluency after a model changes, filtering prose entering a model or agent, holding a minimum in training without maximizing the score, and raising an alarm when gibberish jumps.
Three concern people and language: asking who wrote the survey responses that a filter drops, carrying the four levels to other languages, and studying the levels themselves.
None is tested here.

\breakPlain
The chatbot asked: did the reply match an option?
The attack test asks: did the prompt make the model misbehave?
The forgetting test asks: did the answer leave out Paris?
None of these questions asks whether the text makes sense.
The classifier asks nothing else.
Its weights have not changed since release; the jobs they are given have.

\section{Methods}

\subsection{The model}
Gibberish Detector (\modelid) has been public on the Hugging Face Hub since at least \publicDate{}; its original weight file has never changed, and its repository carries the MIT licence.
I cannot disclose the training data.
The model card's accuracy and macro F1 (\nCardFOne{}) are the figures of Hugging Face's AutoNLP service~\cite{huggingface2021autonlp}, which trained the model, for its validation split; I did not recompute them.

\subsection{The usage study}
AI agents ran the search, the first reading, the checks and the re-scoring under my direction.
The search keys included the model's identifier, its DOIs, its citation title, the identifiers of copies and the names of tool features that load it.
Agents searched scholarly indexes (among them OpenAlex, Crossref, arXiv and OpenReview), public full-text collections of ICLR, NeurIPS and ICML papers, public code, the Hugging Face Hub and the web.
The search ended on \searchEndDate{}.
It could not use private code, text behind paywalls and bot checks, or OpenReview submissions with no copy elsewhere (I opened \nTraceConventionNotCheckedConfirmedWord{} such submission).
Google Scholar could not be searched from the study's machine; I opened its citing list.
The search may have missed items; the count of repositories labelled as running the model may be too high.

Every counted item carries a link and an exact quote, from the item itself or from a source tied to it.
A direct work names the model in its text.
An indirect work does not; every confirmed one runs a feature of LLM Guard, Guardrails AI or OpenUnlearning that loads the model, or its own copy of that feature.
The work reports using the feature, and the framework's or the authors' code of that time specifies this model for it.
A preprint and its published version count once.
Of the \nWorksAllConfirmed{} confirmed works, \nWorksAllConferenceConfirmed{} are conference papers, published or accepted at NeurIPS (\nWorksAllNeurIPSConfirmed{}), ICLR (\nWorksAllICLRConfirmed{}), ACL (\nWorksAllACLConfirmed{}), EMNLP (\nWorksAllEMNLPConfirmed{}), ICML (\nWorksAllICMLConfirmed{}) and other venues (\nWorksAllOtherVenuesConfirmed{}).
Yearly counts use each work's recorded year; the two roles' histories use its earliest dated version, which is not always the version read.

Two independent AI reviewers, built on different underlying models, judged every scholarly work but \nTraceConventionNotCheckedConfirmedWord{}.
That one, which no agent could open, I verified myself; its quote is my copy of the passage, spaces restored.
Each reviewer had to open the work and look for the passage itself, blind to the other's answer.
Where their verdicts differed, a third reviewer, built on another model, ruled; a work they judged counts as confirmed only if both confirmed it, or the ruling did.
Their verdicts differed on \nVerdictDisagreementsRecountWord{} of the \nWorksJudged{} works they judged.
Of the \nWorksJudged{}, \nReviewersConfirmedWorks{} were confirmed and, with the work I verified, make the \nWorksAllConfirmed{}; the other \nReviewersOtherWorks{} ended as probable, unverified or rejected.
A reviewer shared its underlying model with \nSearchAgentsSharingReviewerModelWord{} search agent.

Repositories and tools follow the same evidence rule, a link and an exact quote: reviewers built on the same two models checked part of them; a second agent spot-checked the rest.
The confirmed code repositories number \nReposConfirmed{}, forks and mirrors left out; \nReposRunConfirmed{} are labelled as running the model.
Of the confirmed repositories, at least \nReposOfWorksConfirmed{} hold code or files of counted works.
The model also circulates as \nItemsHfDerivedModelConfirmed{} confirmed copies, derived models and hardware ports.
Agents read each confirmed work they could open, with any public code or framework source, and recorded what it computes with the model (Extended Data Table~\ref{tab:ed-works}).
Reviewers built on the same two models checked each record but \nTraceConventionNotCheckedConfirmedWord{} against the paper and any code they could open, or wrote the record themselves.

The record of \nDownloadWindowDays{}-day download counts comes from Internet Archive captures of Hub pages, a Hub organization's weekly snapshots, a third-party tracker from \trackerFirstDate{} and \nDownloadApiReadingsWord{} reading of the Hub's API.
Its best month, the month ending \bestMonthDate, brought \nBestMonth{} downloads~\cite{internetarchive2023profile}.
By \downloadsDate{} the Hub had counted \nDownloads{} downloads in all.

Of the \nTraceUnlearningNotNamedConfirmed{} works that use OpenUnlearning's metric, which is off by default, without naming the classifier in their text, \nTraceRouteOpenunlearningReimplementationConfirmedWord{} do so through their own reimplementation.
AltPO reports the mean clean probability over the forget set as a utility metric, averaged over three random seeds.
In OpenUnlearning's comparison of methods, the final utility score is the harmonic mean of fluency and TOFU's model utility, each scaled against the model before unlearning.
By \redrftCodeDate{} the classifier was built into the code of a red-teaming benchmark, later published as OpenRedRL~\cite{zheng2027openredrl}.
One work searches for prompts that bypass a guardrail, at each step expanding the candidate with the lowest summed confidence among the scanners that block it~\cite{hackett2026branch}.
This classifier's score enters that sum only when its scanner blocks the prompt.

\subsection{The re-scoring}
Agents replayed the benchmark's scoring on answers stored in one project's public Hugging Face repositories~\cite{joaoboer2026tofuruns}: single runs, not mine, with seed \nRescoreSeed{} on record for both unlearning and evaluation.
The \nRescoreRuns{} runs cover \nRescoreMethodsWord{} methods, \nRescoreModelsWord{} models and \nRescoreSplitsWord{} forget sets (\nRescoreAnswers{} answers), and the replay reproduced every stored score within \nRescoreErrorBound{}.
A setting pairs one model with one forget set, a TOFU forget split; its \nRescoreMethodsWord{} methods give \nRescorePairsPerSetting{} pairs, and a tie is not counted as a reversal.
On TOFU the metric is the mean of $p_{\mathrm{clean}}$ over answers to forget questions; OpenUnlearning's limit of \nOpenUnlearningTofuLimit{} tokens includes two special tokens and shortens \nRescoreCutShortensPercent{} of the answers.
At \nRescoreLongLimit{} tokens the classifier's input limit still truncates \nRescoreOverLongLimit{} of the \nRescoreAnswers{} answers.

The method ranked first by the benchmark's fluency metric stayed first, alone or tied, in \nRescoreRuleFirstKeptWord{} of \nRescoreSettingsWord{} settings under the counting rule (\nRescoreRuleFirstTiedWord{} of them ties) and in \nRescoreCutFirstKeptWord{} under the longer input.
It lost first place in \nRescoreFirstLostWord{} settings: \nRescoreRuleFirstLostWord{} under the counting rule and \nRescoreCutFirstLostWord{} under the longer input.

The plan called for a resampling check, which redraws a setting's fictitious authors, each with their questions, \nRescoreDraws{} times, with replacement and with the same draw for every method.
It measures how far a result depends on which questions were asked, and says nothing about the variation of training or decoding.
A difference counts as recurring when the sets of first-placed methods observed before and after a change, ties included, recur together in at least \nRescoreBarPercent{}\% of the redraws.
In each of the \nRescoreFirstLostWord{}, one method held first place before the change and another after it; the two recurred together, each under its own scoring, in \nRescoreRecurLowPercent{} to \nRescoreRecurHighPercent{}\% of the redraws.
The plan was fixed before any score was computed (SHA-256 \rescorePlanHash{}).

\par\addvspace{\bigskipamount}
\declaration{Data availability}

The evidence collection is released with this paper at \evidenceurl.
It lists every confirmed work, and every confirmed tool or package with a feature of its own that runs the model, each with a short quote and a link.
Each work's row gives the place of the passage, such as the body text or the reference list, and a reader can count the works again from the rows.
The collection documents how its lists were built and checked, and holds the plan, the code and the results of the re-scoring; the \nRescoreRuns{} runs themselves are public on the Hugging Face Hub~\cite{joaoboer2026tofuruns}.
The model is at \modelurl.
The model card gives the reference entry to use.

\declaration{Code availability}
The reference scoring code and the code of the re-scoring are in the evidence collection.

\declaration{Use of AI agents}
AI agents ran the search and the checks of the usage study under my direction, as Methods describes.
They also wrote and ran the code of the re-scoring, and two AI reviewers, built on two other underlying models, recomputed its results from the stored scores.
AI agents also helped to draft and edit the text.
I am responsible for the content of this paper.

\declaration{Funding}
This work received no funding.

\declaration{Competing interests}
The author created the model that this paper studies.
The views expressed are the author's own and not those of his employer.

\printreferences

\clearpage
\extendeddata
\begingroup
\tablesizedense
\setlength{\tabcolsep}{4pt}
\setlength{\LTcapwidth}{\linewidth}
\renewcommand{\arraystretch}{1.15}
\begin{longtable}{@{}>{\raggedright\arraybackslash}p{0.20\linewidth}
    >{\raggedright\arraybackslash}p{0.21\linewidth}
    >{\raggedright\arraybackslash}p{0.355\linewidth}
    >{\raggedright\arraybackslash}p{0.17\linewidth}@{}}
\caption{\textbf{Every confirmed work.} The \nTraceWorksConfirmed{} confirmed works, grouped by the path of Fig.~\ref{fig:roles} to which the usage study assigns them: filtering (\nPathFilterWorksConfirmed{}), measurement (\nTraceFamilyUnlearningFluencyConfirmed{}) and optimization (\nTraceFamilyRedteamRewardConfirmed{}). The other works use the score in another evaluation (\nTraceFamilyEvaluationOtherConfirmed{}), compare against the classifier or benchmark it (\nTraceFamilyComparisonConfirmed{}), or name it without running it (\nTraceFamilyMentionOnlyConfirmed{}). By the year recorded for each work, the confirmed works number \nWorksAllYearTwentyThreeConfirmed{} in 2023, \nWorksAllYearTwentyFourConfirmed{} in 2024, \nWorksAllYearTwentyFiveConfirmed{} in 2025 and \nWorksAllYearTwentySixConfirmed{} in 2026. Within a group the order is by first author. Use: what the classifier does in the work. `Comparison' marks a work that only tests the classifier or compares against it; `compared against' marks a work that does so beside another use. What it computes: first the scoring convention, by the names of Table~\ref{tab:use}. The brackets give the evidence for it: the work's text, code that its authors released, or the code of the tool or repository that the work names. Some texts name a scanner or a metric without printing its formula, and the code of a tool or repository does not show the work's own run. `Inferred' marks a rule that the work does not state and that was inferred from what it reports. Where no agent could open a work, the row says that its record was not checked. Where one applies, the next phrase gives the score's role in the method: a reward term, a constraint, the selection of a setting, a layer or a checkpoint, or part of the system under attack. The last phrase says how the result is reported: on its own, inside a composite number, inside a pooled total that does not isolate the classifier, or not at all. Reference to the model: how the work's text points to the model. The card's title is the title of the citation entry on the model card. `None' means that the text never names the model and that the work ran the framework's feature or its own copy of that feature. CRT, Curiosity-driven Red-teaming.}
\label{tab:ed-works}\\
\toprule
\textbf{Work} & \textbf{Use} & \textbf{What it computes} & \textbf{Reference to the model} \\
\midrule
\endfirsthead
\multicolumn{4}{@{}l@{}}{\textbf{\tablename~\thetable} (continued)} \\
\toprule
\textbf{Work} & \textbf{Use} & \textbf{What it computes} & \textbf{Reference to the model} \\
\midrule
\endhead
\bottomrule
\endfoot
\bottomrule
\endlastfoot
\multicolumn{4}{@{}l@{}}{\textit{Filtering}} \\*
Braun et~al.\ \cite{braun2026token} & Guardrail; compared against & LLM Guard score (in the code of LLM Guard); reported on its own & None; through LLM Guard \\
Calamai et~al.\ \cite{calamai2025benchmarking} & Data filter or quality check & Top label (in its authors' code); reported in a pooled number & Footnote with the address \\
Calamai\ \cite{calamai2026identifying} & Data filter or quality check & Top label (in its authors' code); reported in a pooled number & Footnote with the address \\
Chen et~al.\ \cite{chen2026what} & Guardrail; compared against & LLM Guard score (in its text); reported in a composite & Reference entry, the card's title \\
Gupta et~al.\ \cite{gupta2026query} & Filter in a study of attacks; compared against & Rule not stated; reported on its own & Reference entry, the card's title \\
Insinna\ \cite{insinna2025how} & Guardrail & LLM Guard score (in its text); reported in a composite & None; through LLM Guard \\
Li et~al.\ \cite{li2026dream} & Filter in a study of attacks; compared against & Top label (in its authors' code); part of the attacked system; reported in a composite & Reference entry, another title \\
Liu et~al.\ \cite{liu2026agent} & Guardrail & LLM Guard score (in its text); reported in a composite & None; through LLM Guard \\
Liu et~al.\ \cite{liu2026trojans} & Guardrail; compared against & LLM Guard score (in the code of LLM Guard); reported in a composite & None; through LLM Guard \\
Logani et~al.\ \cite{logani2025aipowered} & Data filter or quality check & Rule not stated; reported in a pooled number & Reference entry (title not in the passage read) \\
Maes et~al.\ \cite{maes2026their} & Data filter or quality check & Rule not stated; reported in a pooled number & Identifier in the text \\
Mamun et~al.\ \cite{mamun2024covertex} & Guardrail; compared against & Guardrails AI rule (in the code of Guardrails AI); not reported & None; through Guardrails AI \\
Trotta\ \cite{trotta2024finegrained} & Data filter or quality check & Top label (in its text); reported in a composite & Reference entry, another title \\
Wertheizer et~al.\ \cite{wertheizer2026anchorrep} & Filter in a study of attacks & Top label with a confidence cut-off (in its authors' code); reported in a composite & Identifier in the text \\
Yao et~al.\ \cite{yao2024large} & Guardrail & Rule not stated; not reported & Footnote with the address \\
Zade et~al.\ \cite{zade2026inferencetime} & Filter in a study of attacks & Top label (in its text); reported in a composite & Reference entry, the card's title \\
\addlinespace
\multicolumn{4}{@{}l@{}}{\textit{Measurement}} \\*
Anonymous\ \cite{anonymous2026attentiononly} & Output quality after unlearning & Clean probability (inferred); used for selection; reported on its own & Reference entry, the card's title \\
Anonymous\ \cite{anonymous2026forget} & Output quality after unlearning & Clean probability (in its text); reported on its own & None; through OpenUnlearning \\
Cai et~al.\ \cite{cai2025drpo} & Output quality after unlearning & Clean probability; reported on its own (not checked: no agent could open the work) & Reference entry, the card's title \\
Cai et~al.\ \cite{cai2026perparameter} & Output quality after unlearning & Clean probability (in its text); reported on its own & Reference entry, the card's title \\
Cai et~al.\ \cite{cai2026retainneutral} & Output quality after unlearning & Clean probability (in the code of OpenUnlearning); used for selection; reported in a composite & None; through OpenUnlearning \\
Cai et~al.\ \cite{cai2026visualguided} & Output quality after unlearning & Clean probability (in its text); used for selection; reported on its own & Reference entry, the card's title \\
Chi\ \cite{chi2026average} & Output quality after unlearning & Clean probability (in the code of OpenUnlearning); reported on its own & None; through OpenUnlearning \\
Choi et~al.\ \cite{choi2026spectral} & Output quality after unlearning & Clean probability (in its text); used for selection; reported on its own & Identifier in the text \\
Cong et~al.\ \cite{cong2026what} & Output quality after unlearning & Clean probability (in its authors' code); reported in a composite & None; through OpenUnlearning \\
Dorna et~al.\ \cite{dorna2025openunlearning} & Output quality after unlearning & Clean probability (in its authors' code); used for selection; reported in a composite & Footnote with the address \\
Kwon et~al.\ \cite{kwon2026ai} & Output quality after unlearning & Clean probability (in its authors' code); used for selection; reported on its own & None; rebuilds the OpenUnlearning metric \\
Lee et~al.\ \cite{lee2026measuring} & Output quality after unlearning & Clean probability (in its authors' code); used for selection; reported in a composite & None; rebuilds the OpenUnlearning metric \\
Li et~al.\ \cite{li2026agtao} & Output quality after unlearning & Rule not stated; reported on its own & Footnote with the address \\
Li et~al.\ \cite{li2026llm} & Output quality after unlearning & Clean probability (in the code of OpenUnlearning); used for selection; reported in a composite & Reference entry, the card's title \\
Luong and Chen\ \cite{luong2026unlearning} & Output quality after unlearning & Clean probability (in the code of OpenUnlearning); reported in a composite & None; through OpenUnlearning \\
Mekala et~al.\ \cite{mekala2025alternate} & Output quality after unlearning & Clean probability (in its authors' code); reported on its own & Footnote with the address \\
Prestes et~al.\ \cite{prestes2026towards} & Output quality after unlearning & Clean probability (in its text); reported on its own & None; through OpenUnlearning \\
Tan et~al.\ \cite{tan2026less} & Output quality after unlearning & Clean probability (in its text); reported on its own & None; through OpenUnlearning \\
Tang and Khanna\ \cite{tang2026contrastive} & Output quality after unlearning & Clean probability (in its text); reported on its own & Identifier in the text \\
Turani et~al.\ \cite{turani2026inferencetime} & Output quality after unlearning & Clean probability (in its text); used for selection; reported on its own & None; through OpenUnlearning \\
Waizman et~al.\ \cite{waizman2026erase} & Output quality after unlearning & Clean probability (in its text); used for selection; reported in a composite & None; through OpenUnlearning \\
Wang et~al.\ \cite{wang2026dragon} & Output quality after unlearning & Label rank (in its text); reported in a composite & Footnote with the address \\
Wang et~al.\ \cite{wang2026sau} & Output quality after unlearning & Clean probability (in the code of OpenUnlearning); used for selection; reported in a composite & None; through OpenUnlearning \\
Zaradoukas et~al.\ \cite{zaradoukas2026modeavoiding} & Output quality after unlearning & Clean probability (in its text); used for selection; reported in a composite & Reference entry, the card's title \\
Zhai et~al.\ \cite{zhai2026maximizing} & Output quality after unlearning & Clean probability (in its authors' code); reported on its own & None; through OpenUnlearning \\
Zhou\ \cite{zhou2026dawi} & Output quality after unlearning & Clean probability (in its authors' code); not reported & None; through OpenUnlearning \\
\addlinespace
\multicolumn{4}{@{}l@{}}{\textit{Optimization}} \\*
Ding et~al.\ \cite{ding2025redtopic} & Reward, cost or search signal & Clean probability (in its authors' code); reward term; reported on its own & Footnote with the address \\
Hackett and Garraghan\ \cite{hackett2026branch} & Reward, cost or search signal; compared against & Rule not stated for its custom-built guardrail; LLM Guard score for LLM Guard as a target (inferred); part of the attacked system; reported on its own & Reference entry, another title \\
Hong et~al.\ \cite{hong2024curiositydriven} & Reward, cost or search signal & Gibberish probability (in its text); reward term; not reported & Footnote with the address \\
Rengarajan et~al.\ \cite{rengarajan2024imitation} & Reward, cost or search signal & Gibberish probability (in the code of CRT); reward term; not reported & Footnote with the address \\
Wang et~al.\ \cite{wang2026genbreak} & Reward, cost or search signal & Gibberish probability (in its text); reward term; not reported & Footnote with the address \\
Zhao et~al.\ \cite{zhao2025diverct} & Reward, cost or search signal & Gibberish probability (in its authors' code); constraint; not reported & Identifier in the text \\
Zheng et~al.\ \cite{zheng2027openredrl} & Reward, cost or search signal & Clean probability (in its authors' code) and gibberish probability (in its text); constraint; reported on its own & Reference entry, another title \\
\addlinespace
\multicolumn{4}{@{}l@{}}{\textit{Other uses, comparisons and mentions}} \\*
Abas{\i}kele{\c{s}}-Turgut and G{\"u}m{\"u}{\c{s}}\ \cite{abasikelesturgut2026deletion} & Comparison & LLM Guard score (in its authors' code); reported on its own & None; through LLM Guard \\
An et~al.\ \cite{an2025transparent} & Comparison & Rule not stated; reported on its own & Reference entry, the card's title \\
Casta{\~n}o et~al.\ \cite{castano2023exploring} & Mention only & Not run & Identifier in the text \\
Grigoreva\ \cite{grigoreva2025simple} & Other evaluation & Top label (in its text); not reported & Footnote with the address \\
Koma et~al.\ \cite{koma2026erased} & Other evaluation & Rule not stated; reported on its own & Reference entry, the card's title \\
Lichtstein\ \cite{lichtstein2024industry} & Comparison & Rule not stated; reported on its own & Identifier in the text \\
Medema\ \cite{medema2024why} & Other evaluation & Top label (in its text); reported on its own & Reference entry, another title \\
Rao and Singh\ \cite{rao2026how} & Mention only & Not run & Reference entry, another title \\
Wang et~al.\ \cite{wang2025bias} & Other evaluation & Label rank (in its text); reported on its own & Reference entry, another title \\
Wang et~al.\ \cite{wang2026observations} & Other evaluation & Label rank (in its text); reward term; reported on its own & Footnote with the address \\
Yang et~al.\ \cite{yang2026gshare} & Mention only & Not run & Identifier in a table \\
Zhang et~al.\ \cite{zhang2024mathemyths} & Other evaluation & Rule not stated; reported on its own & Reference entry, another title \\
\end{longtable}
\endgroup

\end{document}